\documentclass[preprint,12pt,authoryear]{elsarticle}

\usepackage{amssymb}
\usepackage{amsmath}
\usepackage{booktabs}
\usepackage{multirow}
\usepackage{tikz}
\usepackage{pgfplots}
\pgfplotsset{compat=1.18}
\usepackage{algorithm}
\usepackage{algorithmic}
\usepackage{placeins}
\usepackage{xurl}
\usepackage{microtype}
\usepackage[hidelinks]{hyperref}
\journal{Computers \& Operations Research}

\begin{document}

\begin{frontmatter}

\title{When Does Learning Improve Heuristic Pricing for Graph Coloring?
From Static to Dynamic Vertex Scoring}

\author[inst1,inst2]{Nikolai Antonov\corref{cor1}}
\ead{antonni1@fel.cvut.cz}

\author[inst1]{Přemysl Šůcha}

\author[inst3]{Broos Maenhout}

\author[inst1]{Mikoláš Janota}

\cortext[cor1]{Corresponding author}

\affiliation[inst1]{organization={Czech Technical University in Prague, Czech Institute of Informatics, Robotics and Cybernetics},
  addressline={Jugoslávských partyzánů 1580/3},
  city={Prague},
  postcode={160 00},
  country={Czech Republic}}

\affiliation[inst2]{organization={Czech Technical University in Prague, Faculty of Electrical Engineering},
  addressline={Technická 2},
  city={Prague},
  postcode={166 27},
  country={Czech Republic}}

\affiliation[inst3]{organization={Ghent University, Faculty of Economics and Business Administration, Department of Business Informatics and Operations Management},
  addressline={Tweekerkenstraat 2},
  city={Ghent},
  postcode={9000},
  country={Belgium}}

\begin{abstract}
\widowpenalties 3 10000 10000 0\relax
In this paper, we consider branch-and-price (B\&P) for graph coloring and focus on heuristic pricing in column generation (CG). A state-of-the-art pricing heuristic, MLPH, uses a machine learning (ML) model to assign vertex scores that guide the randomized construction of independent sets. Our main question is when using ML in this role improves the overall algorithm's performance and when it actually adds no value. We first consider static scoring, in which vertex scores remain fixed during the construction of each independent set. Within a unified CG and B\&P framework, we show that a training-free heuristic outperforms MLPH by using the dual values of the restricted master problem directly as vertex scores. Our analysis helps to explain this result: the dual values already distinguish well between vertices inside and outside high-quality pricing solutions, so a learned static scorer must improve on a strong ranking available at negligible computational cost.

Rather than treating these findings as evidence against using ML for pricing, we turn to dynamic scoring, in which vertex scores are updated after each selection. We propose three learned pricing heuristics that rank the available vertices using dual values and features of the current residual graph. Trained and evaluated separately on several distinct families of random graphs, all three heuristics outperform both static and non-learned dynamic baselines in root-node CG and reduce the mean final B\&P optimality gap.

\end{abstract}

\begin{keyword}
graph coloring \sep branch-and-price \sep column generation \sep
machine learning for combinatorial optimization \sep heuristic pricing
\end{keyword}

\end{frontmatter}

\section{Introduction}
\label{sec:introduction}

Machine learning (ML) is increasingly used to guide decisions in combinatorial optimization by exploiting regularities across problem instances~\citep{Bengio2021}. However, integrating ML into an optimization algorithm raises a question beyond the choice of model architecture: what role should learning play to provide a meaningful improvement over existing methods? We investigate this question in the context of heuristic pricing for graph coloring using branch-and-price (B\&P). In B\&P, linear relaxations are solved through column generation (CG), which uses a maximum-weight independent set (MWIS) pricing problem to find improving columns. Since MWIS is NP-hard, an efficient heuristic pricing is important for reducing the computational burden of the overall algorithm.

The Machine-Learning Pricing Heuristic (MLPH)~\citep{Shen2022} is a state-of-the-art method that follows a prediction-sampling paradigm: learned vertex scores guide the sampling-based construction of independent sets. Notably, these scores remain fixed throughout the construction of each independent set, an approach we refer to as \emph{static scoring}. In our previous work~\citep{AntonovEtAl2026}, we introduced Dual-Weighted Sampling (Dual), which uses the dual values of the restricted master problem (RMP) directly as vertex scores, without any need for training or feature engineering. We showed that the Dual heuristic outperforms MLPH and other pricing methods within a unified CG and B\&P framework. While this result establishes Dual as a strong non-learned baseline, it also leaves two open questions: why does learned scoring fail to outperform dual-based scoring in this static setting, and can ML improve heuristic pricing when used differently?

We examine two ways of using ML in heuristic pricing. First, we compare learned and non-learned approaches to static scoring and analyze why using the RMP dual solution directly can outperform learned scores. Second, we propose a different use of ML, one in which a model guides the sequential construction of independent sets. After each selection, we remove the chosen vertex and its neighbors and update vertex scores on the remaining graph (the residual graph). We refer to this approach as \emph{dynamic scoring}. We begin with Neighbour-Dual, a non-learned baseline that uses the GWMIN2 scoring rule of \citet{Sakai2003} to guide sampling. We then develop learned pricing heuristics that rank the available vertices using dual information and features of the current residual graph.

We evaluate these approaches within a unified CG and B\&P framework in which only the pricing method varies. Our experiments proceed in three stages. First, we compare Dual with existing ML-based and non-learned pricing methods on the benchmark used in the original evaluation of MLPH~\citep{Shen2022}. Second, to explain the effectiveness of Dual, we measure how strongly its scores favor vertices belonging to high-quality pricing solutions. Finally, we test whether learned pricing heuristics can exploit structural patterns shared by graphs of the same family. To do so, we generate synthetic graph families from fixed distributions, train the models separately for each family, and evaluate the resulting heuristics against static and non-learned dynamic baselines. This comparison distinguishes the benefit of dynamic updates from the additional contribution of learning. For both static and dynamic pricing, we assess how the choice of pricer affects root-node CG and full B\&P.
Our main contributions are as follows:
\begin{itemize}
    \item \textbf{Empirical analysis of static scoring.}
    Building on the results of \citet{AntonovEtAl2026}, we re-evaluate static pricing methods using a substantially faster implementation of the CG and B\&P routines shared by all pricers. We show that Dual outperforms MLPH and use it as the static baseline for evaluating our dynamic heuristics. We complement this evaluation with an analysis showing that vertices in the best-found pricing solution tend to have higher RMP dual values than vertices outside it.

    \item \textbf{Dynamic prediction-sampling.}
    To improve on static scoring, we propose using dynamic scoring within the prediction-sampling paradigm. We train an ML model on successive steps in the construction of high-quality independent sets to re-rank the available vertices after each selection using dual values and features of the current residual graph.

    \item \begin{samepage}
    \textbf{Learned dynamic pricing heuristics for specific graph families.}
    Within this scheme, we propose three pricing heuristics and train their models separately for each graph family. On Erd\H{o}s--R\'enyi (ER) and stochastic block model (SBM) graphs, all three heuristics outperform both Dual and Neighbour-Dual in root-node CG and reduce the mean final B\&P gap.\par
    \end{samepage}
\end{itemize}

The remainder of the paper is organized as follows. Section~\ref{sec:related_work} reviews approaches to graph coloring and applications of ML in CG and B\&P. Section~\ref{sec:problem} presents the graph coloring formulation, column generation, and the MWIS pricing problem. Section~\ref{sec:methodology} describes the static and dynamic pricing methods, including the learned ranking models. Section~\ref{sec:experiments} presents the experimental setup and results, while Section~\ref{sec:conclusion} concludes the paper. Details of the unified CG and B\&P implementation are provided in \ref{app:algorithms}.

\section{Related Work}
\label{sec:related_work}

\subsection{Exact Solution Approaches to Graph Coloring}

The graph coloring problem (GCP) is a fundamental combinatorial optimization problem that has been addressed by both exact and heuristic approaches. Comprehensive reviews are provided by \citet{MalagutiToth2010} and \citet{Lewis2021}. In this paper, we focus on exact methods and their heuristic components rather than on purely heuristic GCP solvers. Exact approaches include mixed-integer linear programming formulations solved by branch-and-cut~\citep{MendezDiaz2006}, branch-and-bound algorithms~\citep{SanSegundo2012,Furini2017}, constraint programming (CP) and Boolean satisfiability formulations~\citep{HebrardKatsirelos2020,HeuleCP2022,Faber2024}, decision diagrams~\citep{vanHoeve2021}, and B\&P based on set covering~\citep{MehrotraTrick1996}. The B\&P approach has been developed further in subsequent work~\citep{Morrison2016,Zheng2026}. Research on B\&P follows two complementary directions: improving integrated solvers as a whole and developing individual components that can later be integrated into state-of-the-art solvers. The latter direction isolates the contribution of each component.

Modern B\&P solvers for the GCP combine column generation and branching with methods for finding feasible colorings and computing lower bounds on the chromatic number. For example, \citet{Zheng2026} propose BPCOL+, which achieves state-of-the-art performance, solving more DIMACS instances to optimality than the other solvers tested under the same conditions. It combines heuristic pricing with exact pricing based on zero-suppressed decision diagrams (ZDDs) and uses dual information from the set-covering formulation to reduce the set of candidate columns. Although their heuristic pricing does not use ML, the authors report findings relevant to our study: the full configuration solves more instances to optimality than variants with individual pricing components modified or disabled. This highlights the importance of assessing individual and combined component effects, as also emphasized in broader computational studies~\citep{Patel2024,Berthold2012}.

Research on individual B\&P components seeks to reduce the effort needed to find good colorings and prove optimality. Examples include primal coloring heuristics, which provide upper bounds on the chromatic number~\citep{Brelaz1979,MalagutiMonaciToth2008,Mostafaie2020}; RMP stabilization, which aims to reduce dual oscillations~\citep{Malaguti2011}; numerically safe lower bounds, which support reliable optimality proofs~\citep{Held2012}; and branching strategies, which can reduce the number of difficult pricing subproblems solved during the search~\citep{Morrison2014}. Pricing is another component studied within this direction. Research on pricing includes both heuristics for quickly generating improving columns and exact algorithms based on CP and ZDDs~\citep{GualandiMalucelli2012,Morrison2016}.

\subsection{Machine Learning in Branch-and-Price for Graph Coloring}
\label{subsec:ml_bp_gcp}

ML has been applied at several stages of CG and B\&P. One established way is the initialization of the column pool for root-node CG, where feasible colorings produced by ML-based heuristics can provide both an incumbent and the corresponding columns. Examples include a long short-term memory model with a correction procedure, proposed by \citet{DasAhmad2019} for register-allocation interference graphs, and a proximal policy optimization approach by \citet{CumminsVeras2024} that constructs colorings and analyzes sensitivity to vertex relabeling. Another initialization strategy is to generate candidate columns and select a promising subset: \citet{SunErnst2023} generate a large pool through sampling and use a classifier to retain columns predicted to appear in an optimal integer solution. The selected pool is used to warm-start a CG-based coloring heuristic.

ML has also been used to make repeated RMP solves more efficient. After a pricing call generates candidate columns, \citet{Morabit2021} use a learned filtering algorithm to add only the most promising subset to the RMP. By limiting the growth of the master problem, this procedure reduces the cost of subsequent reoptimizations. \citet{ChiNeurIPS2022} instead formulate column selection as a sequential reinforcement-learning problem, with the additional goal of reducing the number of CG iterations. Another line of RMP-oriented research concerns stabilization. \citet{ShenStabilization2024} predict optimal dual solutions and use them within an adaptive stabilization scheme for graph coloring. Their scheme reduces dual oscillations and accelerates CG convergence.

In many applications, graph coloring instances share similar characteristics, so heuristic pricing can be tailored to their specific structure. As \citet{Bengio2021} state, ML is particularly well suited to learning algorithmic decisions over a relevant distribution of combinatorial optimization instances. We adopt this perspective and examine whether ML can improve the efficiency of heuristic pricing. To do so, we identify strong non-learned baselines and develop learned pricing methods tailored to particular graph families. Subsection~\ref{subsec:ml_pricing_gcp} reviews ML-based heuristic pricing, and Subsection~\ref{subsec:assessing_ml} discusses how to assess the contribution of learning and identifies the remaining gap in GCP pricing.

\subsection{Machine Learning in Heuristic Pricing}
\label{subsec:ml_pricing_gcp}

Among the components of CG, pricing is typically the main computational bottleneck for the GCP, because each iteration requires solving an NP-hard MWIS problem~\citep{Morrison2016,Shen2022}. MLPH~\citep{Shen2022} is a state-of-the-art ML-based pricing heuristic. At every CG iteration, a linear support vector machine (SVM) uses features derived from the current RMP dual solution and the graph structure to assign each vertex a static score, which reflects the likelihood that the vertex belongs to a high-quality independent set. A randomized sampling procedure then uses the resulting score distribution to construct independent sets as candidate columns. This design follows the prediction-sampling paradigm~\citep{ml4co-bench}, which is also used for the maximum independent set problem and related combinatorial problems~\citep{li_gnn_tree_search,ahn_lwd_mis,coexpander}. 

Adaptive Solution Prediction (ASP)~\citep{Shen2023} extends MLPH by using feedback from previously sampled independent sets to update vertex features and scores for further sampling. As in MLPH, the scores remain fixed during the construction of each independent set.

\subsection{Assessing the Contribution of Machine Learning}
\label{subsec:assessing_ml}

A growing body of work questions whether learned components genuinely account for the gains attributed to them. \citet{boether-critique} show that the scores produced by a graph neural network (GNN) in a tree-search solver for the maximum independent set problem can be replaced by random values without degrading performance; they show that the solver's performance is instead driven by kernelization and the surrounding search procedure. \citet{revisiting_sampling_co} find that learning-based methods can be outperformed by a non-learned alternative on standard maximum independent set benchmarks at comparable or shorter runtimes. In vehicle routing, \citet{Santana2023} similarly report no significant advantage of GNN heatmaps over simple distance-based guidance. These findings highlight the importance of comparing ML with relevant and carefully selected baselines before attributing gains to learning.

MLPH is a particularly relevant case for component-level analysis because its learned scorer is embedded in a separate randomized sampling procedure. Although MLPH achieved state-of-the-art performance by accelerating CG and improving the resulting B\&P algorithm, its evaluation does not isolate the learned scorer from the sampling procedure. In addition, its scores remain fixed throughout the construction of each independent set. Consequently, two questions remain to be addressed: why direct dual-based scoring is effective, and whether learning can provide further gains when the current prediction-sampling paradigm is extended. Following this perspective, our methodology considers scoring rules of different forms, including static and dynamic guidance. It also examines learned models alongside simple yet effective non-learned alternatives. Section~\ref{sec:methodology} presents these methods, and Section~\ref{sec:experiments} reports their experimental evaluation.

\section{Problem Formulation}
\label{sec:problem}

Let $G = (V, E)$ be an undirected graph with vertex set $V$ and edge set $E$. For each vertex $v\in V$, let $N(v)=\{u\in V:(u,v)\in E\}$ denote its set of neighbors. A subset of vertices $S \subseteq V$ is an independent set if no two vertices in $S$ are adjacent in $G$. The GCP asks for a partition of $V$ into the minimum number of independent sets, also referred to as color classes. This minimum number is called the chromatic number of $G$ and is denoted by $\chi(G)$. Equivalently, the GCP seeks the smallest number of independent sets whose union covers $V$.

We use the standard set covering formulation of the GCP~\citep{MehrotraTrick1996}, defined over the family $\mathcal{I}$ of all independent sets of the graph. Its linear programming relaxation is
\begin{equation}\label{eq:gcp}
    \min\bigl\{\textstyle\sum_{S \in \mathcal{I}} y_S
    \;:\;
    \textstyle\sum_{S \in \mathcal{I}: v \in S} y_S \geq 1 \;\; \forall v \in V,\;\;
    y_S \geq 0 \;\; \forall S \in \mathcal{I}
    \bigr\}.
\end{equation}
In the integer formulation, $y_S \in \{0,1\}$ indicates whether the independent set $S$ is selected for the cover. In the relaxation, $y_S$ is the nonnegative weight assigned to $S$, and the total weight of the sets containing each vertex must be at least one.

Since the number of independent sets can grow exponentially with $|V|$, an explicit enumeration of the entire family $\mathcal{I}$ is computationally intractable. For this reason, the linear relaxation in Equation~\eqref{eq:gcp} is typically solved by means of column generation. In this approach, the optimization is initially performed on an RMP that involves only a subset $\mathcal{I}' \subseteq \mathcal{I}$ of independent sets, and additional ones are generated dynamically through the iterative solution of a pricing subproblem. Since each independent set corresponds to a column of the constraint matrix in Equation~\eqref{eq:gcp}, independent sets are referred to as \emph{columns}.

For each vertex $v \in V$, let $\pi_v \geq 0$ be the dual value of its covering constraint in an optimal RMP solution. The column corresponding to an independent set $S$ has unit cost, so its \emph{reduced cost} is
\begin{equation}
\bar{c}_S = 1 - \sum_{v \in S} \pi_v .
\label{eq:reduced_cost}
\end{equation}
If this value is negative, $S$ yields an \emph{improving column} that can be added to the RMP. Minimizing $\bar{c}_S$ is equivalent to maximizing the total dual weight of $S$, which gives the MWIS pricing problem:
\begin{equation}\label{eq:mwis}
    \max\bigl\{\textstyle\sum_{v \in V} \pi_v x_v
    \;:\;
    x_u + x_v \leq 1 \;\; \forall (u,v) \in E,\;\;
    x_v \in \{0,1\} \;\; \forall v \in V
    \bigr\}.
\end{equation}
Here $x_v$ indicates whether vertex $v$ belongs to the independent set. To generate an improving column, a heuristic only needs to find an independent set of weight greater than one. If the maximum weight is at most one, the current RMP solution is optimal for the full linear relaxation in Equation~\eqref{eq:gcp}~\citep{BertsimasTsitsiklis1997}.

To obtain an integer optimal solution, column generation is embedded within a branch-and-bound framework, yielding a B\&P method~\citep{Barnhart1998,MehrotraTrick1996}. At each node, the linear relaxation is solved by column generation and provides a lower bound for that node; child nodes are created by branching on whether two vertices receive the same color (see \ref{app:algorithms} for details). Feasible integer colorings discovered during the search provide upper bounds on $\chi(G)$, while the smallest lower bound among the open nodes, rounded up, provides a global lower bound. The algorithm terminates when the two bounds coincide, which proves optimality, or when a predefined computational limit is reached. In the latter case, we report the best coloring found and the final global lower bound.

\section{Solution Methodology}
\label{sec:methodology}

In this section, we describe pricing methods within the prediction-sampling paradigm. We begin with static pricing methods, in which vertex scores are assigned before an independent set is constructed and kept fixed throughout this process. We consider both learning-based score assignment and the Dual heuristic, which uses the dual values already available from the RMP. We then extend the prediction-sampling framework to account for changes in the residual graph as the independent set is being constructed. In this dynamic setting, we consider both a rule that requires no training and ML-based methods that use dual values together with information about the current state of the graph.

\subsection{Static Pricing}
\label{sec:static_pricing}

\subsubsection{Prediction-Sampling with Static Scores}
\label{ps_paradigm_static}

Within the prediction-sampling paradigm~\citep{Shen2022}, columns are generated in two stages: (i) assigning vertex scores and (ii) using these scores to construct independent sets. Given the graph $G$ and the RMP dual solution $\pi$ at the current CG iteration, a scoring method assigns scores $s_v\in\mathbb{R}_{\geq0}$ that guide the stochastic selection of vertices. In the \emph{static} setting, these scores are computed once before sampling and remain fixed throughout the process. Algorithm~\ref{alg:ps} summarizes the procedure for both static and dynamic scores.

\begin{algorithm}[!t]
  \small
  \caption{Prediction-sampling with static or dynamic scores}
  \label{alg:ps}
  \begin{algorithmic}[1]
  \REQUIRE Graph $G=(V,E)$, dual values $\pi$, number of samples $K$, threshold $\varepsilon>0$; fixed scores or a dynamic scoring method
  \ENSURE At most $K$ distinct independent sets with negative reduced cost
  \STATE $C \leftarrow \emptyset$
  \FOR{$k = 1$ \TO $K$}
    \STATE $S \leftarrow \emptyset$, \quad $A \leftarrow V$
    \WHILE{$A \neq \emptyset$}
      \STATE \begin{minipage}[t]{\linewidth}
        \vspace{0pt}
        \begin{tikzpicture}[x=\linewidth,y=1cm,>=stealth,
          scoring/.style={draw,align=left,text width=0.42\linewidth,
            minimum height=2.7cm,inner sep=4pt}]
          \node[scoring] (static) at (0.24,-1.7) {
            \textbf{(a) Static scoring}\\[4pt]
            Use fixed scores $s_v$ for $v\in A$.
          };
          \node[scoring] (dynamic) at (0.76,-1.7) {
            \textbf{(b) Dynamic scoring}\\[4pt]
            Compute scores $s_v\geq0$ for $v\in A$ using current $S$ and $A$.
          };
          \draw (0.5,0) -- (0.5,-0.15);
          \draw[->] (0.5,-0.15) -| (static.north);
          \draw[->] (0.5,-0.15) -| (dynamic.north);
          \draw (static.south) -- (0.24,-3.3) -- (0.76,-3.3) -- (dynamic.south);
          \draw[->] (0.5,-3.3) -- (0.5,-3.65);
        \end{tikzpicture}
      \end{minipage}
      \IF{$\sum_{u \in A} s_u < \varepsilon$}
        \STATE Choose $v \in A$ uniformly at random
      \ELSE
        \STATE Choose $v \in A$ with probability $s_v / \sum_{u \in A} s_u$
      \ENDIF
      \STATE $S \leftarrow S \cup \{v\}$, \quad $A \leftarrow A \setminus \bigl(\{v\} \cup N(v)\bigr)$
    \ENDWHILE
    \STATE $\bar{c}_S \leftarrow 1-\sum_{v\in S}\pi_v$
    \IF{$\bar{c}_S < 0$}
      \STATE $C \leftarrow C \cup \{S\}$
    \ENDIF
  \ENDFOR
  \RETURN $C$
  \end{algorithmic}
\end{algorithm}

To construct a single independent set, we start with $S=\varnothing$ and the set of available vertices $A=V$. At each step, we select a vertex $v$ from $A$ with probability $s_v/\sum_{u\in A}s_u$. If the total score $\sum_{u\in A}s_u$ is below the threshold $\varepsilon$, we choose $v$ uniformly at random. After adding $v$ to $S$, we remove it and its neighbors $N(v)$ from $A$ to keep $S$ independent; this continues until $A$ is empty. We note that the scores $s_v$ remain fixed, but the selection probabilities are renormalized as $A$ shrinks. 

In this way, we construct $K$ independent sets, each time starting from $S=\varnothing$, $A=V$ and using the same score vector. For each set, we compute its reduced cost and retain only improving columns. Duplicates are removed, so fewer than $K$ columns may be returned. We remark that the procedure described above does not depend on how vertex scores are obtained. In the next subsection, we consider methods that use this procedure with different static scoring rules.

\subsubsection{Static Pricing Methods}
\label{sec:static_pricing_methods}

\paragraph{MLPH}

MLPH, proposed by \citet{Shen2022}, uses a trained ML model to assign vertex scores. Its input features combine information about the RMP dual values, graph structure and statistics computed from random independent sets generated beforehand. The ML model is a linear SVM trained to distinguish between vertices that belong to optimal pricing solutions and those that do not. The labels are obtained with an exact solver. At inference time, we apply the logistic function to the SVM output $d_v$ for each vertex to obtain its sampling score. The resulting scores are used for sampling and remain fixed throughout the pricing call.

\paragraph{Dual-Weighted Sampling}

The Dual heuristic uses the static variant of Algorithm~\ref{alg:ps} with the RMP dual values directly as vertex scores, $s_v=\pi_v$. These values are already available after solving the RMP at each CG iteration, so the method requires no training, additional feature computation, or ML inference. Despite its simplicity, this rule uses information directly from the pricing objective: each $\pi_v$ gives the contribution of vertex $v$ to the weight of an independent set. The same idea may extend to other column-generation problems with additive pricing objectives. When dual values provide nonnegative weights for individual solution components, they can also serve as sampling scores. Comparing Dual with learned methods therefore allows us to assess whether learning to transform the available dual information improves column generation.

\paragraph{Other Pricing Methods}

To assess the effect of a particular vertex-scoring rule, we also consider Random and Uniform scoring methods, which use the static variant of Algorithm~\ref{alg:ps} but assign scores without using information from either the graph structure or the RMP dual solution. Random assigns the same score $s_v=1/|V|$ to every vertex, so the next vertex is selected without any preference or guidance. Uniform rule draws scores $s_v\sim\mathcal{U}(0,1)$ independently before each pricing call, thereby isolating the effect of random differences in vertex scores.

In addition to the methods based on the prediction-sampling procedure, we consider ant colony optimization (ACO) and FastWClq, which were used as baselines by \citet{Shen2022}. These approaches use their own heuristic search procedures. ACO guides the search for independent sets using pheromone values that are updated based on the solutions found during the search. FastWClq instead solves a maximum-weight clique problem on the complement of the original graph, where each clique corresponds to an independent set of the original graph with the same weight.

Finally, we consider three pricing methods based on integer linear programming (ILP) and CP solvers: Exact-ILP, Heuristic-ILP, and CP. Exact-ILP solves the pricing formulation presented in Section~\ref{sec:problem} and extracts the best $K$ improving independent sets from the solver's solution pool; if fewer than $K$ such sets are available, or if the pricing time limit is reached, it returns the improving solutions found by that point. Heuristic-ILP uses the same formulation as Exact-ILP but allows stopping with a nonzero primal-dual gap and can therefore return improving columns without proving optimality. CP uses IBM ILOG CP Optimizer to enumerate up to $K$ independent sets with negative reduced cost, but without requiring them to attain the minimum reduced cost, unlike Exact-ILP.

\subsection{Dynamic Pricing}
\label{sec:dynamic_pricing}

We consider two ways to update vertex scores during the construction of an independent set: a non-learned rule based on dual values and learned models that also use features of the residual graph.

\subsubsection{Prediction-Sampling with Dynamic Scores}
\label{ps_paradigm_dynamic}

Dynamic scoring follows the sampling procedure described in Section~\ref{ps_paradigm_static}, with one difference: before each vertex selection, we recompute the scores using the current partial independent set $S$ and the set of available vertices $A$. The subgraph induced by $A$ is the residual graph. When we remove the selected vertex and its neighbors, some of the remaining vertices may lose available neighbors. Recomputing their scores allows the next selection to reflect these changes. Algorithm~\ref{alg:ps} shows both the static and dynamic variants.

\subsubsection{Dynamic Pricing Methods}
\label{sec:dynamic_pricing_methods}

\paragraph{Dynamic Dual-Based Scoring Rule}

We first consider a simple non-learned dynamic scoring rule, referred to as Neighbour-Dual. It uses the GWMIN2 scoring rule of \citet{Sakai2003} with RMP dual values as weights, but samples a vertex in proportion to its score rather than choosing one with the highest score. For an available vertex $v\in A$, we define the score as $s_v=\pi_v/(\pi_v+\sum_{u\in N(v)\cap A}\pi_u)$. We set the score to zero when the denominator is zero. The score represents the share of $\pi_v$ in the total dual weight of $v$ and its available neighbors; selecting $v$ would make these neighbors unavailable. Since the RMP dual values are nonnegative, the resulting scores are also nonnegative and can be used directly in the dynamic variant of Algorithm~\ref{alg:ps}. Unlike the static Dual rule, Neighbour-Dual adapts the vertex scores to changes in the residual graph by accounting for the current set of available neighbors. It therefore provides a non-learned dynamic baseline for assessing the additional benefit of learned scoring rules.

\begin{table}[!t]
\centering
\begingroup
\footnotesize
\setlength{\tabcolsep}{3pt}
\begin{tabular}{@{}p{0.20\linewidth}p{0.54\linewidth}cc@{}}
\toprule
Feature group & Features & \shortstack{Basic\\set} & \shortstack{Extended\\set} \\
\midrule
\raggedright\hyphenpenalty=10000\exhyphenpenalty=10000 Dual and structural information & \raggedright \hangindent=1.7em\hangafter=1\noindent\makebox[1.7em][l]{1.}Own dual value $\pi_v$.\par \hangindent=1.7em\hangafter=1\noindent\makebox[1.7em][l]{2.}Sum of neighbour dual values.\par \hangindent=1.7em\hangafter=1\noindent\makebox[1.7em][l]{3.}Number of neighbours divided by $|A|$. & $\checkmark$ & $\checkmark$ \\
\addlinespace
\raggedright\hyphenpenalty=10000\exhyphenpenalty=10000 Comparison with neighbours & \raggedright \hangindent=1.7em\hangafter=1\noindent\makebox[1.7em][l]{4.}Neighbour-Dual score.\par \hangindent=1.7em\hangafter=1\noindent\makebox[1.7em][l]{5.}Own dual value minus the largest neighbour dual value. & $\checkmark$ & $\checkmark$ \\
\addlinespace
\raggedright\hyphenpenalty=10000\exhyphenpenalty=10000 Normalized dual information & \raggedright \hangindent=1.7em\hangafter=1\noindent\makebox[1.7em][l]{6.}Own dual value divided by the mean dual value over all available vertices.\par \hangindent=1.7em\hangafter=1\noindent\makebox[1.7em][l]{7.}Sum of neighbour dual values divided by the mean dual value over all available vertices. & $\checkmark$ & $\checkmark$ \\
\addlinespace
\raggedright\hyphenpenalty=10000\exhyphenpenalty=10000 Neighbour dual distribution & \raggedright \hangindent=1.7em\hangafter=1\noindent\makebox[1.7em][l]{8.}Mean neighbour dual value.\par \hangindent=1.7em\hangafter=1\noindent\makebox[1.7em][l]{9.}Largest neighbour dual value divided by the sum of neighbour dual values.\par \hangindent=1.7em\hangafter=1\noindent\makebox[1.7em][l]{10.}Sum of the two largest neighbour dual values. & -- & $\checkmark$ \\
\addlinespace
\raggedright\hyphenpenalty=10000\exhyphenpenalty=10000 Remaining alternatives & \raggedright \hangindent=1.7em\hangafter=1\noindent\makebox[1.7em][l]{11.}Number of neighbours with a dual value above the median over $A$, divided by $|A|$.\par \hangindent=1.7em\hangafter=1\noindent\makebox[1.7em][l]{12.}Fraction of the total dual weight in $A$ belonging to vertices other than $v$ that are not adjacent to $v$. & -- & $\checkmark$ \\
\addlinespace
\raggedright\hyphenpenalty=10000\exhyphenpenalty=10000 Dual-based combinations & \raggedright \hangindent=1.7em\hangafter=1\noindent\makebox[1.7em][l]{13.}Own dual value multiplied by the Neighbour-Dual score.\par \hangindent=1.7em\hangafter=1\noindent\makebox[1.7em][l]{14.}Squared Neighbour-Dual score.\par \hangindent=1.7em\hangafter=1\noindent\makebox[1.7em][l]{15.}Own dual value divided by one plus the sum of neighbour dual values. & -- & $\checkmark$ \\
\addlinespace
\raggedright\hyphenpenalty=10000\exhyphenpenalty=10000 Construction state & \raggedright \hangindent=1.7em\hangafter=1\noindent\makebox[1.7em][l]{16.}Fraction of vertices remaining, $|A|/|V|$.\par \hangindent=1.7em\hangafter=1\noindent\makebox[1.7em][l]{17.}Fraction of total dual weight remaining, $\sum_{u\in A}\pi_u/\sum_{u\in V}\pi_u$.\par \hangindent=1.7em\hangafter=1\noindent\makebox[1.7em][l]{18.}Number of selected vertices scaled as $|S|/10$. & -- & $\checkmark$ \\
\addlinespace
\bottomrule
\end{tabular}
\endgroup
\caption{Dynamic scoring features.}
\label{tab:dynamic-features}
\end{table}

\paragraph{Generalizing Dynamic Dual-Based Scoring with ML}

We propose to generalize the principle underlying Neighbour-Dual: scoring a vertex relative to its available neighborhood. Our idea is to replace the single dual-based relationship with a richer feature representation of the vertex and its local residual-graph context. An ML model then assigns scores representing the current relative preference of the available vertices.

We consider two feature sets containing 7 and 18 features, respectively. The smaller set captures local structural characteristics and dual information about the vertex and its available neighbors, as well as normalized relative dual quantities. The larger feature set extends this representation with more detailed characteristics of the remaining vertices, combinations of dual-based features, and information about progress in constructing the independent set. The complete feature lists are reported in Table~\ref{tab:dynamic-features}. All neighbor statistics are computed on the residual graph. Features that depend on the residual graph or the current partial solution are updated before each vertex selection. Before being passed to the model, each feature is standardized using the mean and standard deviation computed from the training data; these statistics remain fixed during validation and inference.

Based on the described feature sets, we define three ML-based scoring methods. Rank-7 and Rank-18 use linear models with 7 and 18 inputs, respectively, and a single linear output. MLP-18 uses a multilayer perceptron (MLP) with architecture $18\to16\to1$, a $\tanh$ activation function in the hidden layer, and a linear output. Comparing Rank-18 and MLP-18 allows us to assess the benefit of using a nonlinear model with the same input representation. Since the model output can be negative, we apply an exponential transformation to the scores $s_v$ before sampling.

\paragraph{Model Training}

We generate training data in two stages. First, we collect training records during column generation. For a given graph $G$ and CG iteration, we retain the RMP dual solution $\pi$ together with a target independent set $S^\star$, defined as the independent set with the lowest reduced cost found by an ILP solver.
Second, we use each training record to generate a sequence of training states. We first generate several random permutations $(v_1,\ldots,v_{|S^\star|})$ of the vertices in $S^\star$ so that training is not tied to a single vertex-selection order. For each permutation, we start with the full set of available vertices $A_1=V$ and reproduce the construction of $S^\star$ by selecting its vertices in the prescribed order. At each step, we compute the features of all available vertices and define the positive set $P=S^\star\cap A$ and the negative set $Q=A\setminus S^\star$. After each selection, we update $A$ according to Algorithm~\ref{alg:ps} and continue until $S^\star$ is constructed.

Our key observation when choosing the loss function is that the same vertex may belong to some near-optimal solutions while being absent from others. Thus, a negative label for a particular vertex does not necessarily indicate that it is unpromising. We therefore use pairwise ranking loss instead of binary classification with cross-entropy. Pairwise ranking imposes a weaker requirement: rather than reproducing the exact membership of $S^\star$, the model is trained to assign higher scores to available vertices belonging to $S^\star$ than to the remaining available vertices. Assuming both $P$ and $Q$ are non-empty, the loss is defined using the scores before this transformation as $\mathcal{L}=\frac{1}{|P||Q|}\sum_{u\in P}\sum_{v\in Q}\log(1+\exp(s_v-s_u))$.

\section{Experimental Evaluation}
\label{sec:experiments}

In this section, we evaluate the pricing methods introduced in Section~\ref{sec:methodology} within a unified CG and B\&P framework. After describing the experimental setup (Section~\ref{sec:setup}), we first compare static pricing methods, including MLPH and Dual, in root-node CG and full B\&P (Section~\ref{subsec:static-pricing}). We then analyze how well the RMP dual values rank vertices in the best-found pricing solutions above those outside them (Section~\ref{subsec:static-pricing-limits}). Finally, we train and validate dynamic scoring models for specific graph families and compare the resulting heuristics with Dual and Neighbour-Dual in CG and B\&P (Sections~\ref{subsec:dynamic-training}--\ref{subsec:dynamic-pricing}).

\subsection{Experimental Setup}
\label{sec:setup}

\paragraph{Benchmark instances}
We use the 81 Google graph coloring benchmarks\footnote{\url{https://sites.google.com/site/graphcoloring/vertex-coloring}} on which MLPH was originally evaluated~\citep{Shen2022}. On these graphs, we compare static pricing methods (Section~\ref{subsec:static-pricing}) and analyze dual-based scoring (Section~\ref{subsec:static-pricing-limits}). We group these graphs into four macro-families. For each family below, we report the triple (number of instances / mean number of vertices / mean edge density). \emph{Recursive sparse} graphs are sparse but have relatively high chromatic numbers (23/433/0.08). \emph{DIMACS random} graphs include uniform random and planted-coloring graphs, as well as random geometric graphs and their complements (25/556/0.51). \emph{Structured combinatorial} graphs include chessboard conflict graphs and graphs with prescribed chromatic numbers (20/315/0.30). \emph{Real-world} graphs include instances from school timetabling, matrix partitioning, and optical network design (13/736/0.08).

To analyze the proposed use of ML for dynamic scoring on specific graph families, we generate ER and SBM graphs with $n\in\{100,\allowbreak 200,\allowbreak 300\}$ vertices. We use separate graph sets for model training and validation (Section~\ref{subsec:dynamic-training}) and for calibration and evaluation of dynamic pricing methods (Section~\ref{subsec:dynamic-pricing}). For ER graphs, we include each possible edge independently with probability $p\in\{0.10,\allowbreak 0.40,\allowbreak 0.70\}$~\citep{Gilbert1959}. The three values of $p$ define sparse, intermediate-density, and dense families. In the SBM~\citep{Holland1983}, edge probabilities depend on block membership. We use five equal-sized blocks and include edges independently with probabilities $p_{\mathrm{in}}$ within blocks and $p_{\mathrm{out}}$ between blocks. This gives the graphs a group structure that is absent from the ER model and that a learned pricer may exploit. We fix the expected SBM edge density at $\delta=0.40$, matching the intermediate-density ER family, and vary the block structure through the ratio $r=p_{\mathrm{in}}/p_{\mathrm{out}}\in\{2,\allowbreak 1.5,\allowbreak 0.6,\allowbreak 0.25\}$. We pair $r=2$ with $r=0.25$ and $r=1.5$ with $r=0.6$, so that $|p_{\mathrm{in}}-p_{\mathrm{out}}|$ is similar within each pair. This pairing allows us to compare families in which edges are more likely within blocks ($r>1$) with families in which edges are more likely between blocks ($r<1$).

\paragraph{Compared pricing methods}
We first compare the static pricing methods in Section~\ref{sec:static_pricing_methods} and use the best-performing static pricer as a baseline for the dynamic methods in Section~\ref{sec:dynamic_pricing_methods}. We use MLPH rather than its extension ASP~\citep{Shen2023} as the learned static baseline for two reasons. First, MLPH and Dual use the same sampling procedure, so their comparison isolates the scoring rule; ASP, by contrast, uses feedback from previously sampled independent sets to guide further sampling. Second, ASP changes the SVM features, and reproducing it would require retraining without access to the original code, weights, or training data.

For each graph and random seed, all methods start from the same column pool; the seed also controls the random choices of sampling-based pricers. For the paired comparisons, we average each method's results over all runs on each graph. The CG comparison includes every graph. The B\&P comparison includes only graphs on which at least one run of any method completes root-node CG or processes a child node. Bootstrap resampling gives $95\%$ confidence intervals for mean paired differences, and two-sided paired randomization tests give the $p$-values ($p_{\mathrm{stat}}$). Both procedures use 10000 resamples. Within each dataset, stage, and metric, Holm's correction is applied across comparisons with Dual and, for dynamic pricing, separately across comparisons with Neighbour-Dual.

\paragraph{Implementation details}
Our implementation uses Python~3.11 and C++17. All experiments were run on Linux servers with x86-64 CPUs and at least 64\,GB of RAM. We use Gurobi~13 to solve the RMP and the ILP pricing formulation, IBM ILOG CP Optimizer for CP-based pricing, and PyTorch to train the learned models. All pricing methods are evaluated within the unified CG and B\&P framework described in \ref{app:algorithms}. The overall time limits are 3600\,s for root-node CG and 7200\,s for complete B\&P. For MLPH, FastWClq, and ACO, we use the original implementations provided by \citet{Shen2022}. Compared with the implementation of \citet{AntonovEtAl2026}, our unified CG and B\&P framework has been substantially revised and optimized, so differences in absolute runtimes and results under fixed time limits are expected. The code and data are available in a public repository.\footnote{The link will be provided after review.}

\subsection{Static Pricing Performance}
\label{subsec:static-pricing}

In this experiment, we first calibrate the column budget $K$ for each pricing method and then compare their performance in root-node CG and complete B\&P. The budget $K$ limits the number of candidate columns returned per CG iteration. We test $K\in\{50,100,200,500,1000\}$ on the same ten Google benchmark graphs used by \citet{Shen2022} to train MLPH. For each method and each $K$, we average the final RMP objective and the runtime over all calibration runs. The budget is then selected in two steps. First, we find the $K$ with the best (lowest) mean final RMP objective and keep every budget whose mean objective exceeds this best value by at most $0.01$. Second, among the kept budgets, we choose the one with the shortest mean runtime. Using the calibrated budgets, we then evaluate all 81 Google benchmark graphs with five random seeds each, yielding 405 root-node CG and 405 B\&P runs per method. Heuristic-ILP is given a primal-dual gap of $0.1$.

\begin{table}[!t]
\centering
\begin{tabular}{@{}lr@{\hspace{1.5em}}lr@{\hspace{1.5em}}lr@{}}
\toprule
Method & $K$ & Method & $K$ & Method & $K$ \\
\midrule
Dual & 1000 & Random & 1000 & Exact-ILP & 50 \\
MLPH & 500 & ACO & 200 & Heuristic-ILP & 100 \\
Uniform & 1000 & FastWClq & 100 & CP & 100 \\
\bottomrule
\end{tabular}
\caption{Calibrated column budgets.}
\label{tab:static-calibration}
\end{table}

\begin{table}[!t]
\centering
\begingroup
\small
\setlength{\tabcolsep}{3pt}
\begin{tabular*}{\linewidth}{@{\extracolsep{\fill}}lrrrrr@{}}
\toprule
 & \multicolumn{3}{c}{Root-node CG} & \multicolumn{2}{c}{B\&P} \\
\cmidrule(lr){2-4}\cmidrule(lr){5-6}
Method & \shortstack{Converged\\(\%)} & \shortstack{SGM\\runtime (s)} & \shortstack{Mean\\rank} & \shortstack{Mean\\incumbent} & \shortstack{Mean\\gap (\%)} \\
\midrule
Dual & \textbf{62.2} & \textbf{139} & \textbf{1.5} & \textbf{28.5} & \textbf{21.5} \\
MLPH & 52.8 & 230 & 1.6 & 28.8 & 30.1 \\
Uniform & 48.9 & 282 & 2.6 & 28.8 & 34.7 \\
Random & 49.1 & 258 & 2.5 & 28.8 & 34.2 \\
ACO & 47.7 & 404 & 2.6 & 28.7 & 35.4 \\
FastWClq & 52.1 & 305 & 1.9 & 28.6 & 33.5 \\
Exact-ILP & 40.2 & 1061 & 3.4 & 28.8 & 42.6 \\
Heuristic-ILP & 45.2 & 885 & 3.4 & 28.8 & 38.7 \\
CP & 30.1 & 1780 & 4.4 & 28.8 & 52.0 \\
\bottomrule
\end{tabular*}
\endgroup
\par\smallskip
{\small (a) All methods.}
\par\bigskip
\begingroup
\footnotesize
\setlength{\tabcolsep}{2pt}
\begin{tabular*}{\linewidth}{@{\extracolsep{\fill}}lrrrrrrrrrr@{}}
\toprule
 & \multicolumn{6}{c}{Root-node CG} & \multicolumn{4}{c}{B\&P} \\
\cmidrule(lr){2-7}\cmidrule(lr){8-11}
 & \multicolumn{2}{c}{\shortstack{Converged\\(\%)}} & \multicolumn{2}{c}{\shortstack{SGM\\runtime (s)}} & \multicolumn{2}{c}{\shortstack{Mean\\rank}} & \multicolumn{2}{c}{\shortstack{Mean\\incumbent}} & \multicolumn{2}{c}{\shortstack{Mean\\gap (\%)}} \\
\cmidrule(lr){2-3}\cmidrule(lr){4-5}\cmidrule(lr){6-7}\cmidrule(lr){8-9}\cmidrule(lr){10-11}
Family & Dual & MLPH & Dual & MLPH & Dual & MLPH & Dual & MLPH & Dual & MLPH \\
\midrule
\shortstack[l]{Recursive\\sparse} & \textbf{73.9} & 59.1 & \textbf{48} & 135 & \textbf{1.3} & 1.7 & \textbf{6.1} & 6.1 & \textbf{21.3} & 28.5 \\
\addlinespace[3pt]
\shortstack[l]{DIMACS\\random} & \textbf{37.6} & 33.6 & \textbf{740} & 865 & \textbf{1.8} & 1.8 & 82.6 & \textbf{82.6} & \textbf{28.1} & 34.7 \\
\addlinespace[3pt]
\shortstack[l]{Structured\\combinatorial} & \textbf{70.0} & 68.0 & \textbf{68} & 90 & 1.6 & \textbf{1.4} & \textbf{17.9} & 17.9 & \textbf{26.9} & 29.7 \\
\addlinespace[3pt]
Real-world & \textbf{76.9} & 55.4 & \textbf{107} & 196 & \textbf{1.0} & 1.6 & \textbf{15.3} & 16.9 & \textbf{4.6} & 27.7 \\
\addlinespace[3pt]
\bottomrule
\end{tabular*}
\endgroup
\par\smallskip
{\small (b) Dual and MLPH by graph family.}
\caption{Pricing on the Google benchmarks. Boldface indicates the best value before rounding; for exact ties in panel (b), only Dual is bolded.}
\label{tab:static-performance}
\end{table}

\begin{figure}[!t]
\centering
\begingroup
\definecolor{dualcolor}{RGB}{31,119,180}
\definecolor{mlphcolor}{RGB}{230,135,45}
\begin{tikzpicture}
\pgfplotsset{counts axis/.style={
width=0.36\linewidth, height=4.6cm, scale only axis,
xbar=2pt, bar width=6pt, xmin=0, ymin=-0.6, ymax=3.6, y dir=reverse,
ytick={0,1,2,3}, axis y line*=left, axis x line*=bottom,
y axis line style={draw=none}, ytick style={draw=none},
xmajorgrids, grid style={gray!20}, tick align=outside,
tick label style={font=\scriptsize}, label style={font=\small},
scaled x ticks=false,
nodes near coords, nodes near coords align={horizontal},
every node near coord/.append style={font=\scriptsize, text=black,
/pgf/number format/fixed, /pgf/number format/precision=0,
/pgf/number format/fixed zerofill},
}}
\begin{axis}[counts axis,
xmax=25, xtick={0,5,10,15,20,25},
xlabel={(a) Mean columns ($10^3$)},
name=columns,
yticklabels={\shortstack[r]{Recursive\\sparse},\shortstack[r]{DIMACS\\random},\shortstack[r]{Structured\\combinatorial},Real-world},
legend columns=2, legend cell align=left,
legend style={at={(1.07,1.10)}, anchor=south, draw=none, font=\small,
/tikz/every even column/.append style={column sep=1em}},
]
\addplot+[area legend, bar shift=4pt, fill=dualcolor, draw=dualcolor!75!black] coordinates {(6.00356522,0) (5.59965600,1) (6.17515000,2) (11.63104615,3)};
\addlegendentry{Dual}
\addplot+[area legend, bar shift=-4pt, fill=mlphcolor, draw=mlphcolor!75!black] coordinates {(7.29113913,0) (8.88956800,1) (11.99367000,2) (18.38176923,3)};
\addlegendentry{MLPH}
\end{axis}
\begin{axis}[counts axis,
xmax=600, xtick={0,200,400,600},
xlabel={(b) Mean iterations},
at={(columns.east)}, anchor=west, xshift=20pt, yticklabels=\empty,
]
\addplot+[area legend, bar shift=4pt, fill=dualcolor, draw=dualcolor!75!black] coordinates {(199.07826087,0) (379.96000000,1) (261.76000000,2) (156.23076923,3)};
\addplot+[area legend, bar shift=-4pt, fill=mlphcolor, draw=mlphcolor!75!black] coordinates {(235.61739130,0) (420.23200000,1) (367.09000000,2) (187.36923077,3)};
\end{axis}
\end{tikzpicture}
\endgroup
\caption{CG column and iteration counts by graph family.}
\label{fig:static-counts}
\end{figure}
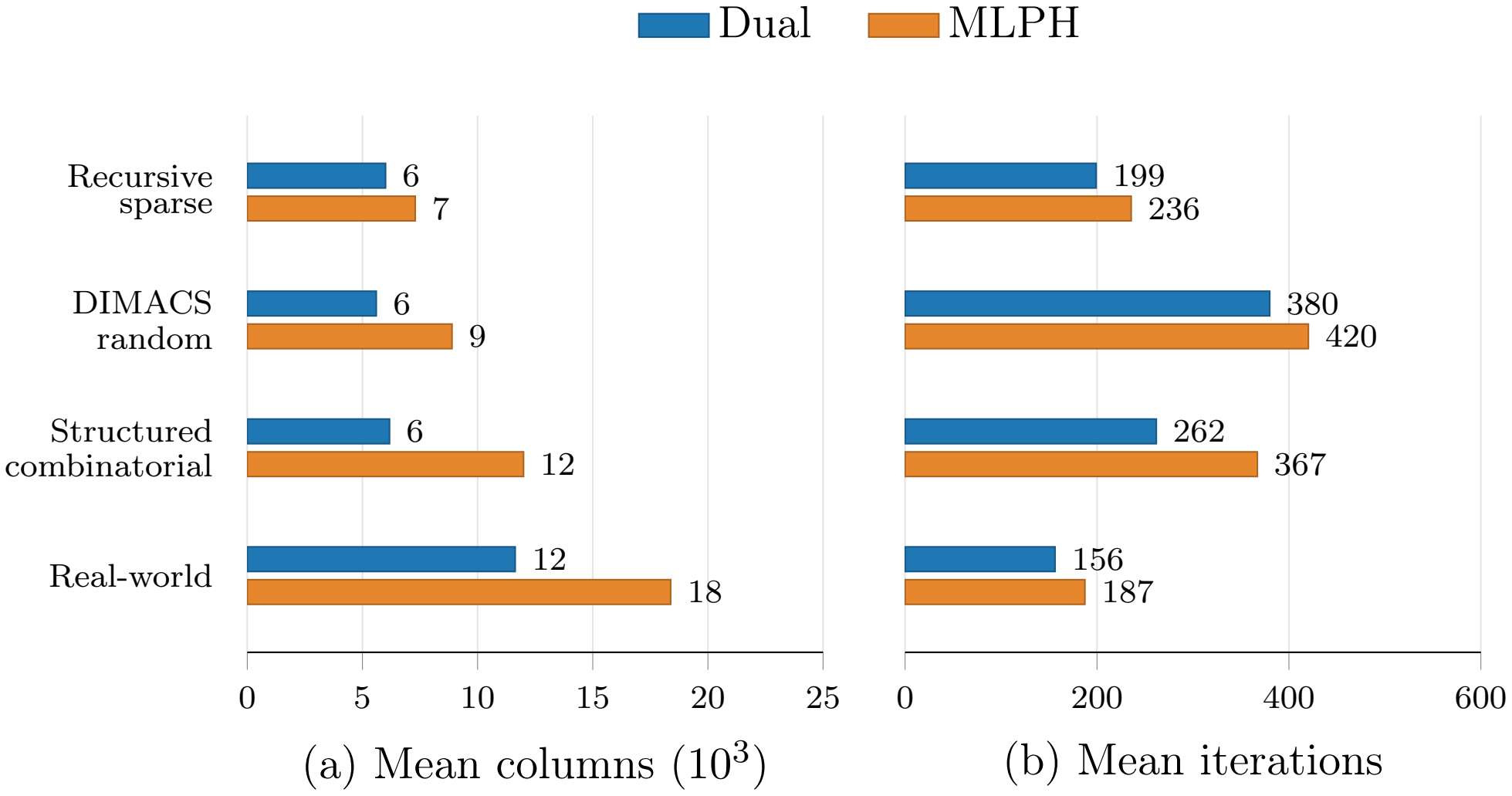

For root-node CG, we report the percentage of runs that converge within the time limit and the shifted geometric mean (SGM) runtime (shift $=1$). To compare the final RMP objectives, we rank methods on each graph from lowest to highest, give ties the same rank, and average these ranks across graphs. For B\&P, we report the mean best incumbent and the mean final relative gap. The gap is computed as $100(UB-LB)/\max(1,UB)$, where $UB$ is the best incumbent and $LB$ is the final global lower bound. Table~\ref{tab:static-performance} summarizes the overall results in panel (a) and compares Dual and MLPH within each macro-family in panel (b). Figure~\ref{fig:static-counts} complements this comparison with the mean numbers of added columns (a) and CG iterations (b).

\paragraph{Discussion}

Calibration selects $K=1000$ for Dual, Uniform, and Random, but $K=500$ for MLPH (Table~\ref{tab:static-calibration}). Dual, Uniform, and Random therefore use the same sampler and sampling budget, allowing us to assess the benefit of dual-based guidance without giving Dual more sampling attempts.

In root-node CG, Dual achieves the best aggregate results on all three metrics, followed by MLPH (Table~\ref{tab:static-performance}). Its SGM runtime is $39.7\%$ lower than MLPH's overall and lower in every macro-family. The reduction is largest on the two sparsest macro-families: about $64\%$ on Recursive sparse graphs and $45\%$ on Real-world graphs, compared with about $24\%$ on Structured combinatorial graphs and $14\%$ on DIMACS random graphs. The runtime advantage is significant against every other method, including MLPH ($p_{\mathrm{stat}}=0.0008$). Despite its larger $K$, Dual adds fewer columns than MLPH in every macro-family and also uses fewer CG iterations (Figure~\ref{fig:static-counts}). The smaller accumulated column pool may reduce the cost of subsequent RMP solves, contributing to the runtime advantage.

In B\&P, Dual achieves the lowest mean incumbent and mean final gap among the compared methods (Table~\ref{tab:static-performance}). Its mean gap is $21.5\%$, compared with $30.1\%$ for MLPH ($p_{\mathrm{stat}}=0.0128$), and is lower in every macro-family. The advantage is particularly pronounced on Real-world graphs: Dual reduces the mean final gap from $27.7\%$ to $4.6\%$ and the mean incumbent from $16.9$ to $15.3$ colors. In the other three macro-families, Dual and MLPH find colorings of nearly identical quality on average, but Dual obtains a stronger final lower bound on average in each family.

\subsection{Dual Values as Static Pricing Guidance}
\label{subsec:static-pricing-limits}

To understand what a learned static scorer would need to improve on, we examine the vertex ranking already available from the RMP dual solution. We first collect data from up to 50 root-node CG iterations with Exact-ILP on each of the 81 Google benchmark graphs. We limit data collection to the first 50 iterations to reduce the influence of tailing-off, when later iterations bring little improvement in the RMP objective. At each iteration, we record the RMP dual solution and the improving column with the lowest reduced cost found within a 600\,s pricing limit. This column is added to the RMP; if no improving column is found, data collection stops for that graph.

We use the area under the receiver operating characteristic curve (AUC)~\citep{Fawcett2006} to measure how well dual values rank the vertices of the recorded independent set above those outside it. For each recorded CG iteration, we consider all pairs consisting of one vertex inside this set and one vertex outside it. AUC is the fraction of these pairs in which the vertex inside the set has the higher dual value, with ties counted as one half. An AUC of $1$ indicates perfect separation: every vertex in the set has a higher dual value than every vertex outside it. Random ranking has an expected AUC of $0.5$. We average AUC over all recorded CG iterations, both for the full Google benchmark suite and separately for each macro-family.
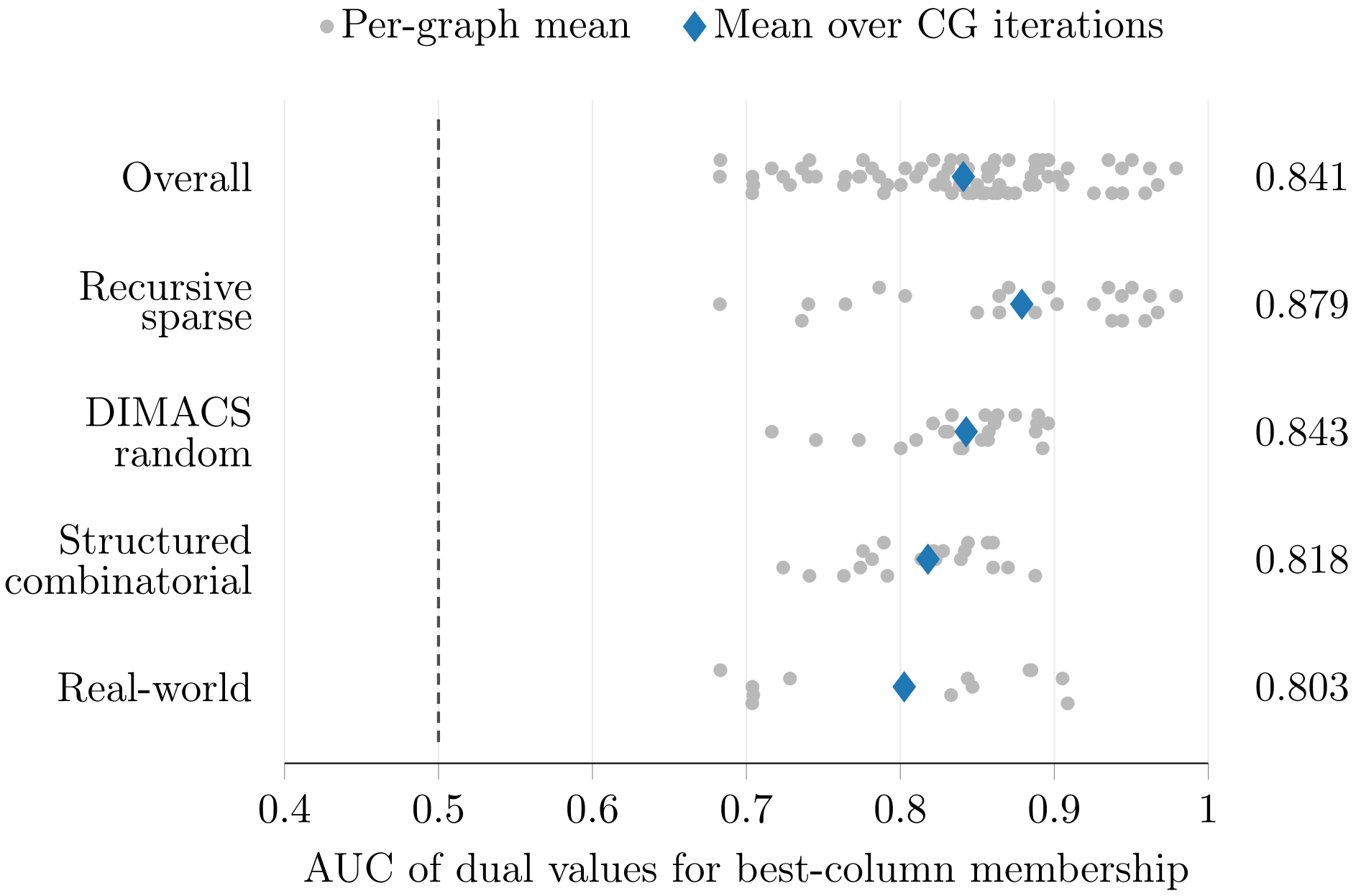
\begin{figure}[!t]
\centering
\begingroup
\definecolor{dualcolor}{RGB}{31,119,180}
\begin{tikzpicture}
\begin{axis}[
width=0.62\linewidth, height=6.1cm, scale only axis,
xmin=0.4, xmax=1, ymin=-0.6, ymax=4.6, y dir=reverse,
xtick={0.4,0.5,0.6,0.7,0.8,0.9,1}, ytick={0,1,2,3,4},
yticklabels={\shortstack[r]{Overall},\shortstack[r]{Recursive\\sparse},\shortstack[r]{DIMACS\\random},\shortstack[r]{Structured\\combinatorial},\shortstack[r]{Real-world}},
axis y line*=left, axis x line*=bottom, tick align=outside,
y axis line style={draw=none}, ytick style={draw=none},
xmajorgrids, grid style={gray!15},
tick label style={font=\small}, label style={font=\small},
xlabel={AUC of dual values for best-column membership},
legend columns=2, legend cell align=left,
legend style={at={(0.5,1.06)}, anchor=south, draw=none, font=\small,
/tikz/every even column/.append style={column sep=1em}},
clip=false]
\addplot[black!70, densely dashed, thick, forget plot] coordinates {(0.5,-0.45) (0.5,4.45)};
\node[anchor=west, font=\small] at (axis cs:1.02,0){0.841};
\node[anchor=west, font=\small] at (axis cs:1.02,1){0.879};
\node[anchor=west, font=\small] at (axis cs:1.02,2){0.843};
\node[anchor=west, font=\small] at (axis cs:1.02,3){0.818};
\node[anchor=west, font=\small] at (axis cs:1.02,4){0.803};
\addplot[only marks, mark=*, mark size=1.6pt, gray!55] coordinates {(0.870395522,-0.130) (0.943858751,-0.065) (0.740260890,0.000) (0.864359279,0.065) (0.944221962,0.130) (0.896230168,-0.130) (0.962085518,-0.065) (0.682744330,0.000) (0.849939120,0.065) (0.937541476,0.130) (0.935194514,-0.130) (0.979188604,-0.065) (0.764334637,0.000) (0.887610180,0.065) (0.959062284,0.130) (0.950423382,-0.130) (0.803148881,-0.065) (0.901852965,0.000) (0.967150828,0.065) (0.855169437,0.130) (0.895911658,-0.130) (0.887903857,-0.065) (0.773019752,0.000) (0.800298678,0.065) (0.833488618,0.130) (0.821197744,-0.130) (0.831151942,-0.065) (0.856972491,0.000) (0.838588394,0.065) (0.863118983,0.130) (0.888809626,-0.130) (0.857464550,-0.065) (0.810222954,0.000) (0.883856401,0.065) (0.843736593,0.130) (0.892417873,-0.130) (0.889600753,-0.065) (0.896021869,0.000) (0.828953644,0.065) (0.852809565,0.130) (0.840425183,-0.130) (0.843962664,-0.065) (0.827814099,0.000) (0.822917862,0.065) (0.860252326,0.130) (0.740968027,-0.130) (0.860250673,-0.065) (0.841823731,0.000) (0.839323553,0.065) (0.869913307,0.130) (0.887601755,-0.130) (0.856688400,-0.065) (0.703908071,0.000) (0.704511110,0.065) (0.703801485,0.130) (0.683121254,-0.130) (0.736004215,-0.065) (0.786261796,0.000) (0.864174677,0.065) (0.925745076,0.130) (0.775690828,-0.130) (0.781688550,-0.065) (0.773972248,0.000) (0.791559625,0.065) (0.789261845,0.130) (0.821509966,-0.130) (0.813691764,-0.065) (0.723894124,0.000) (0.763299482,0.065) (0.874647969,0.130) (0.861247203,-0.130) (0.716480490,-0.065) (0.745174944,0.000) (0.728302598,0.065) (0.846861436,0.130) (0.832931210,-0.130) (0.908684644,-0.065) (0.885155421,0.000) (0.905343390,0.065) (0.870395522,0.870) (0.943858751,0.935) (0.740260890,1.000) (0.864359279,1.065) (0.944221962,1.130) (0.896230168,0.870) (0.962085518,0.935) (0.682744330,1.000) (0.849939120,1.065) (0.937541476,1.130) (0.935194514,0.870) (0.979188604,0.935) (0.764334637,1.000) (0.887610180,1.065) (0.959062284,1.130) (0.950423382,0.870) (0.803148881,0.935) (0.901852965,1.000) (0.967150828,1.065) (0.736004215,1.130) (0.786261796,0.870) (0.864174677,0.935) (0.925745076,1.000) (0.855169437,1.870) (0.895911658,1.935) (0.887903857,2.000) (0.773019752,2.065) (0.800298678,2.130) (0.833488618,1.870) (0.821197744,1.935) (0.831151942,2.000) (0.856972491,2.065) (0.838588394,2.130) (0.863118983,1.870) (0.888809626,1.935) (0.857464550,2.000) (0.810222954,2.065) (0.892417873,2.130) (0.889600753,1.870) (0.896021869,1.935) (0.828953644,2.000) (0.852809565,2.065) (0.840425183,2.130) (0.874647969,1.870) (0.861247203,1.935) (0.716480490,2.000) (0.745174944,2.065) (0.843962664,2.870) (0.827814099,2.935) (0.822917862,3.000) (0.860252326,3.065) (0.740968027,3.130) (0.860250673,2.870) (0.841823731,2.935) (0.839323553,3.000) (0.869913307,3.065) (0.887601755,3.130) (0.856688400,2.870) (0.775690828,2.935) (0.781688550,3.000) (0.773972248,3.065) (0.791559625,3.130) (0.789261845,2.870) (0.821509966,2.935) (0.813691764,3.000) (0.723894124,3.065) (0.763299482,3.130) (0.883856401,3.870) (0.843736593,3.935) (0.703908071,4.000) (0.704511110,4.065) (0.703801485,4.130) (0.683121254,3.870) (0.728302598,3.935) (0.846861436,4.000) (0.832931210,4.065) (0.908684644,4.130) (0.885155421,3.870) (0.905343390,3.935)};
\addlegendentry{Per-graph mean}
\addplot[only marks, mark=diamond*, mark size=3.8pt, dualcolor] coordinates {(0.840940080,0) (0.878898369,1) (0.842760491,2) (0.817921033,3) (0.802517801,4)};
\addlegendentry{Mean over CG iterations}
\end{axis}
\end{tikzpicture}
\endgroup
\caption{AUC of RMP dual values for membership in the best-found column. In each row, the blue diamond and its label give the mean over recorded CG iterations; grey dots give per-graph means.}
\label{fig:static-auc}
\end{figure}

\paragraph{Discussion}

Figure~\ref{fig:static-auc} shows that the mean AUC of the RMP dual values is $0.841$, and the means for individual families lie between $0.8$ and $0.9$. Even the lowest per-graph AUC values are close to $0.7$, and some exceed $0.9$. Consequently, a more advanced learned scorer trained to identify vertices belonging to high-quality pricing solutions needs to improve on the strong ranking that the RMP dual values already provide.

In addition, even a model with a higher AUC must offset its additional computational cost. Dual reuses values already produced by the RMP, so its scoring overhead is negligible. For more advanced ML models, however, feature computation and inference can substantially increase the cost of pricing. In our preliminary experiments, we tested graph neural networks on a tripartite representation of the MWIS formulation, with variable nodes, constraint nodes, and one objective node. The architectures had up to five graph attention layers followed by an MLP classifier with up to four layers. We trained them with a cross-entropy loss to predict whether each vertex belongs to the labelled independent set. These models achieved a slightly higher mean AUC than Dual, but each pricing call took several times longer. In these experiments, the improvement in ranking did not translate into faster CG: Dual completed iterations faster and converged sooner.

\subsection{Training and Validation of Dynamic Pricing Models}
\label{subsec:dynamic-training}

In this experiment, we train and validate the dynamic scoring models described in Section~\ref{sec:dynamic_pricing_methods} separately for each ER and SBM graph family. We generate 60 graphs per size and family and split them into training and validation sets in a 90/10 ratio. For every graph, we collect data from up to 50 root-node CG iterations. As in Section~\ref{subsec:static-pricing-limits}, this limit is intended to reduce the influence of tailing-off on the collected data. In each iteration, we record the RMP dual solution and use the independent set with the lowest reduced cost found by the ILP solver as the label. Each ILP call is limited to 600\,s. If it finds no improving column, an exact fallback is allowed a further 300\,s. If neither the ILP call nor the fallback finds an improving column, we stop data collection for that graph.

For each training record, we uniformly sample up to ten distinct permutations of the vertices in its labelled independent set $S^\star$. These permutations produce training examples with different partial independent sets and different sets of available candidates. We train and validate each model on records from all three graph sizes of its family. Across the seven families, we collected $56\,677$ training records and $6300$ validation records. They yield approximately $6.2$ million training examples and $0.69$ million validation examples. We minimize the pairwise ranking loss defined in Section~\ref{sec:dynamic_pricing_methods} using Adam. The loss is averaged over the examples that contain both positive and negative candidates.

We evaluate the trained models using AUC as defined in Section~\ref{subsec:static-pricing-limits}. For each validation record, we generate random permutations and construct states in the same way as for training. Before each vertex selection, we compute AUC by comparing model scores for available vertices inside and outside the labelled independent set. Validation AUC (vAUC) is the mean of these AUC values across all permutations and validation records. We add a sample to the dataset only if at least one available vertex is inside the labelled set and at least one is outside it. Table~\ref{tab:dynamic-validation} reports vAUC for each model and graph family, with Neighbour-Dual as the non-learned reference.

\begin{table}[!t]
\centering
\begingroup
\small
\setlength{\tabcolsep}{3pt}
\begin{tabular*}{\linewidth}{@{\extracolsep{\fill}}llrrrr@{}}
\toprule
Family & Parameter & Neighbour-Dual & Rank-7 & Rank-18 & MLP-18 \\
\midrule
ER & $p=0.10$ & 0.9496 & 0.9510 & 0.9526 & \textbf{0.9576} \\
ER & $p=0.40$ & 0.9298 & 0.9380 & 0.9456 & \textbf{0.9493} \\
ER & $p=0.70$ & 0.9177 & 0.9355 & 0.9469 & \textbf{0.9499} \\
\midrule
SBM & $r=2$ & 0.9285 & 0.9369 & 0.9444 & \textbf{0.9475} \\
SBM & $r=1.5$ & 0.9292 & 0.9377 & 0.9453 & \textbf{0.9489} \\
SBM & $r=0.6$ & 0.9296 & 0.9384 & 0.9460 & \textbf{0.9494} \\
SBM & $r=0.25$ & 0.9384 & 0.9443 & 0.9496 & \textbf{0.9552} \\
\bottomrule
\end{tabular*}
\endgroup
\caption{Validation AUC by graph family.}
\label{tab:dynamic-validation}
\end{table}

\paragraph{Discussion}

Table~\ref{tab:dynamic-validation} shows that all three learned models improve vAUC over Neighbour-Dual in every graph family. The improvement is already present for Rank-7 and grows further for Rank-18, which uses an extended feature set. The advantage over Neighbour-Dual is particularly pronounced on dense ER graphs: as density increases, the vAUC of Neighbour-Dual decreases more than that of the learned models. MLP-18 achieves the highest vAUC in every family, but its improvement over Rank-18, which uses the same input features, is modest. In five of the seven families, extending the feature set of the linear model (Rank-7 to Rank-18) improves vAUC more than replacing the linear model with an MLP (Rank-18 to MLP-18).

\subsection{Dynamic Pricing for Specific Graph Families}
\label{subsec:dynamic-pricing}

In this experiment, we assess whether ML can add value to pricing through dynamic scoring when models are trained for specific families of structurally similar graphs. We first calibrate the column budget $K\in\{50,100,200,500,1000\}$ separately for each method on ER and SBM graphs, as in Section~\ref{subsec:static-pricing}. For calibration, we run root-node CG with a single fixed random seed on ten graphs for each ER $(n,p)$ combination and five graphs for each SBM $(n,r)$ combination. These graphs are distinct from those used for training, validation, and testing. Each learned pricer uses the model trained for its graph family in Section~\ref{subsec:dynamic-training}. We keep this model fixed throughout calibration and testing.

For every method, $K=1000$ gives both the lowest mean final RMP objective and the shortest mean runtime among the tested budgets. We therefore fix this budget and compare Dual, Neighbour-Dual, and the three learned methods in root-node CG and complete B\&P. We test all methods on the same 50 graphs for each ER $(n,p)$ combination and 30 graphs for each SBM $(n,r)$ combination, with a single fixed random seed. Table~\ref{tab:dynamic-performance} reports the aggregate results for ER in panel (a) and SBM in panel (b), using the same performance metrics and B\&P graph-selection rule as in Section~\ref{subsec:static-pricing}.

\begin{table}[!t]
\centering
\begingroup
\small
\setlength{\tabcolsep}{3pt}
\begin{tabular*}{\linewidth}{@{\extracolsep{\fill}}lrrrrr@{}}
\toprule
 & \multicolumn{3}{c}{Root-node CG} & \multicolumn{2}{c}{B\&P} \\
\cmidrule(lr){2-4}\cmidrule(lr){5-6}
Method & \shortstack{Converged\\(\%)} & \shortstack{SGM\\runtime (s)} & \shortstack{Mean\\rank} & \shortstack{Mean\\incumbent} & \shortstack{Mean\\gap (\%)} \\
\midrule
Dual & 44.7 & 793 & 2.4 & \textbf{31.9} & 34.9 \\
Neighbour-Dual & 45.3 & 746 & 1.9 & \textbf{31.9} & 34.1 \\
Rank-7 & 52.9 & \textbf{503} & \textbf{1.1} & \textbf{31.9} & 24.8 \\
Rank-18 & 53.6 & 521 & 1.1 & \textbf{31.9} & 23.5 \\
MLP-18 & \textbf{54.0} & 538 & 1.5 & \textbf{31.9} & \textbf{22.4} \\
\bottomrule
\end{tabular*}
\endgroup
\par\smallskip
{\small (a) ER graphs.}
\par\bigskip
\begingroup
\small
\setlength{\tabcolsep}{3pt}
\begin{tabular*}{\linewidth}{@{\extracolsep{\fill}}lrrrrr@{}}
\toprule
 & \multicolumn{3}{c}{Root-node CG} & \multicolumn{2}{c}{B\&P} \\
\cmidrule(lr){2-4}\cmidrule(lr){5-6}
Method & \shortstack{Converged\\(\%)} & \shortstack{SGM\\runtime (s)} & \shortstack{Mean\\rank} & \shortstack{Mean\\incumbent} & \shortstack{Mean\\gap (\%)} \\
\midrule
Dual & 33.3 & 854 & 2.6 & \textbf{16.1} & 36.0 \\
Neighbour-Dual & 33.3 & 791 & 1.9 & \textbf{16.1} & 36.0 \\
Rank-7 & 38.1 & 606 & 1.2 & \textbf{16.1} & 28.5 \\
Rank-18 & \textbf{40.0} & \textbf{587} & \textbf{1.1} & \textbf{16.1} & \textbf{25.9} \\
MLP-18 & 34.4 & 613 & 1.3 & \textbf{16.1} & 34.5 \\
\bottomrule
\end{tabular*}
\endgroup
\par\smallskip
{\small (b) SBM graphs.}
\caption{Pricing on ER and SBM graphs.}
\label{tab:dynamic-performance}
\end{table}

\paragraph{Discussion}

In root-node CG, Neighbour-Dual improves the mean rank and SGM runtime over Dual on both datasets, but changes the convergence rate only slightly. All three learned methods outperform both baselines in convergence rate, SGM runtime, and mean rank on both datasets (Table~\ref{tab:dynamic-performance}). On ER, for example, the SGM runtimes of the learned methods range from $503$ to $538$\,s, compared with $793$\,s for Dual and $746$\,s for Neighbour-Dual. For the learned methods, the mean time per heuristic pricing call is about $6$--$18$ times that of Neighbour-Dual, depending on the method and dataset. Nevertheless, the learned methods achieve lower overall CG runtimes, so the additional pricing cost is offset by the improvements in CG performance.

This experiment also shows that the higher vAUC of MLP-18 in Section~\ref{subsec:dynamic-training} does not guarantee better CG performance. On ER, Rank-7 achieves the lowest SGM runtime and mean rank, whereas MLP-18 converges most often. On SBM, Rank-18 leads on all three CG metrics despite the higher vAUC of MLP-18. The mean time per heuristic pricing call on SBM is about twice as high for MLP-18 as for Rank-18, which may partly explain why MLP-18 performs worse there.

In B\&P, all three learned methods reduce the mean final gap relative to both Dual and Neighbour-Dual on both datasets (Table~\ref{tab:dynamic-performance}). All methods use the same number of colors on each graph and prove optimality on the same instances. Smaller gaps therefore reflect stronger lower bounds. MLP-18 achieves the smallest mean gap on ER, and Rank-18 on SBM. For each dataset and metric (CG convergence rate, SGM runtime, and mean final gap), the best learned method outperformed both baselines ($p_{\mathrm{stat}}<0.0005$ in all comparisons). Neighbour-Dual leaves the gaps almost unchanged relative to Dual. These results show that learning can improve pricing when it combines dual values with information about the residual graph at each construction step. This benefit does not require a complex architecture: on both datasets, even a linear model achieved a smaller mean final B\&P gap than either Dual or Neighbour-Dual.

\section{Conclusion}
\label{sec:conclusion}

This paper examines when ML adds value to heuristic pricing for graph coloring. First, we assess learned static scoring against a simple alternative: using the available RMP dual values directly as vertex scores. Second, we compare dual values for vertices inside and outside the best-found pricing solutions. This helps to explain the effectiveness of dual-based scoring and to assess the scope for improvement through learning. Third, we propose three learned pricing heuristics in which models trained for specific graph families guide sequential vertex selection using dual values and the current residual graph. In the static comparison, MLPH performs worse than the lightweight, training-free Dual heuristic, whose scores already favor vertices in high-quality pricing solutions. Since these scores come directly from the RMP, Dual requires no additional computation for scoring. On the ER and SBM families, however, all three learned heuristics outperform both Dual and Neighbour-Dual in root-node CG and reduce the mean final B\&P gap.

The methodological contribution is to separate the benefit of learning from the benefit of the procedure used to construct columns. In the static setting, learned scores and dual values guide the same sampling procedure, so we can assess whether learning improves on the information already available from the RMP. In the dynamic setting, Neighbour-Dual updates scores without training, which separates the effect of dynamic updates from the additional benefit of learning. We compare Rank-7 with Rank-18 to assess the benefit of additional features, and Rank-18 with MLP-18 to assess the benefit of nonlinear scoring with the same features. These methods are then evaluated in CG and B\&P to assess their benefit within the entire framework rather than their performance in isolation.

The experiments confirm Dual as a strong static baseline and demonstrate the benefits of learned dynamic pricing for specific graph families. On the Google benchmarks, Dual achieves a lower SGM runtime in root-node CG and a smaller mean final B\&P gap than MLPH. In our preliminary experiments, more advanced static models improved AUC only slightly but substantially increased pricing time. On ER and SBM graphs, even the linear Rank-7 model reduces root-node CG runtime and the mean final B\&P gap relative to both Dual and Neighbour-Dual. MLP-18 achieves the highest validation AUC in every family, but on SBM graphs the linear Rank-18 model converges more often and achieves a smaller final gap. Even a linear model can improve on dual values alone by taking the current residual graph into account.

Our findings motivate future work on the effectiveness of ML in heuristic pricing beyond graph coloring. Natural candidates are column-generation problems in which all columns share the same fixed cost and pricing maximizes the sum of nonnegative dual values associated with the selected elements. Examples include bin packing and cutting stock, where pricing takes the form of a knapsack problem. As in the MWIS setting, extending prediction-sampling to these problems would require problem-specific construction rules and dynamic features that reflect feasibility constraints and the current partial solution. A complementary direction is to develop strong non-learned pricing baselines that exploit the available optimization information and the problem structure.

\section*{Acknowledgements}

This research is supported by the European Union under the OP JAK project \href{https://roboprox.eu/}{ROBOPROX} (reg. no. CZ.02.01.01/\allowbreak{}00/\allowbreak{}22\_008/\allowbreak{}0004590), and by the Grant Agency of the Czech Technical University (project no. SGS25/\allowbreak{}144/\allowbreak{}OHK3/\allowbreak{}3T/\allowbreak{}13).

\clearpage
\appendix

\section{Unified CG and B\&P Framework}
\label{app:algorithms}
\label{sec:cg_bp_architecture}

Algorithms~\ref{alg:cg} and~\ref{alg:bp} summarize the unified CG and B\&P framework. Our settings follow \citet{Shen2022}, with two modifications to isolate the effect of pricing. First, the root RMP contains $|V|$ random independent sets rather than $10|V|$, plus DSATUR columns~\citep{Brelaz1979}. This pool reduces the risk of masking the pricer's effect; at the same time, the $|V|$ sampled columns together with the DSATUR columns provide a substantially stronger start than single-vertex columns alone, so early iterations are not spent recovering from a weak RMP. The pool is identical across methods for each graph and seed. DSATUR runs only at the root, rather than at every B\&P node as in \citet{AntonovEtAl2026}. This excludes DSATUR as a source of further incumbent improvements during branching.

\begin{algorithm}[!ht]
  \linespread{1}\small
  \caption{Column generation for GCP}
  \label{alg:cg}
  \begin{algorithmic}[1]
  \REQUIRE Graph $G$, initial columns $\mathcal{P}_0$, pricer $M$, column budget $K$, threshold $\varepsilon$, time limit $T$
  \ENSURE Final columns, RMP solution, and convergence status
  \STATE $\mathcal{P} \leftarrow \mathcal{P}_0$;\quad $\mathrm{converged} \leftarrow \mathrm{false}$
  \STATE $(z,\lambda,\pi) \leftarrow \textsc{SolveRMP}(\mathcal{P})$
  \WHILE{elapsed time $< T$}
    \STATE $C \leftarrow \textsc{Price}(G,\pi,M,K,\varepsilon)$
    \hfill\COMMENT{improving columns only}
    \IF{$C = \emptyset$}
      \STATE $(C,\mathrm{proven}) \leftarrow \textsc{ExactMWIS}(G,\pi,\varepsilon,60\text{ s})$
      \hfill\COMMENT{first improving column}
      \IF{$C = \emptyset$ \AND $\mathrm{proven}$}
        \STATE $\mathrm{converged} \leftarrow \mathrm{true}$;\quad \textbf{break}
      \ENDIF
    \ENDIF
    \STATE \textbf{if} $C = \emptyset$ \textbf{then continue}
    \hfill\COMMENT{RMP unchanged}
    \STATE $\mathcal{P} \leftarrow \mathcal{P} \cup C$
    \STATE $(z,\lambda,\pi) \leftarrow \textsc{SolveRMP}(\mathcal{P})$
  \ENDWHILE
  \RETURN $(\mathcal{P},z,\lambda,\pi,\mathrm{converged})$
  \end{algorithmic}
\end{algorithm}

\begin{algorithm}[!t]
  \linespread{1}\small
  \caption{Branch-and-price for GCP}
  \label{alg:bp}
  \begin{algorithmic}[1]
  \REQUIRE Graph $G$, pricer $M$, column budget $K$, threshold $\varepsilon$, time limit $T$
  \ENSURE Best coloring value found, $z^*$
  \STATE $(z^*, \mathcal{C}_{\mathrm{DS}}) \leftarrow \textsc{DSATUR}(G)$
  \STATE $r \leftarrow \textsc{CreateNode}(\emptyset)$;\quad $\mathcal{P}_r \leftarrow \textsc{InitialPool}(G,\mathcal{C}_{\mathrm{DS}})$
  \STATE $(L_r,z_r,\lambda_r,\mathcal{P}_r) \leftarrow \textsc{SolveNode}(r,\mathcal{P}_r)$
  \hfill\COMMENT{CG (Algorithm~\ref{alg:cg}) and bound $L_r$}
  \STATE \textbf{if} $\lambda_r$ is integral \textbf{then} $z^* \leftarrow \min\{z^*,z_r\}$
  \STATE $\mathcal{S} \leftarrow \{r\}$
  \hfill\COMMENT{open nodes, ordered by lower bound}
  \WHILE{$\mathcal{S} \neq \emptyset$ \AND elapsed time $< T$}
    \STATE $n \leftarrow \textsc{ExtractMin}(\mathcal{S},L)$
    \STATE \textbf{if} $\lceil L_n \rceil \geq z^*$ \textbf{then break}
    \STATE $(i,j) \leftarrow \textsc{RyanFosterPair}(n,\lambda_n)$
    \STATE \textbf{if} no pair is available \textbf{then break}
    \FOR{$b \in \{\textsc{Same}(i,j),\; \textsc{Diff}(i,j)\}$}
      \STATE $c \leftarrow \textsc{Child}(n,b)$;\quad $\mathcal{P}_c \leftarrow \textsc{Filter}(\mathcal{P}_n,b)$
      \STATE $(L_c,z_c,\lambda_c,\mathcal{P}_c) \leftarrow \textsc{SolveNode}(c,\mathcal{P}_c)$
      \STATE \textbf{if} $c$ is infeasible \textbf{then continue}
      \STATE \textbf{if} $\lambda_c$ is integral \textbf{then} $z^* \leftarrow \min\{z^*,z_c\}$
      \IF{$\lceil L_c \rceil < z^*$}
        \STATE $\textsc{Insert}(\mathcal{S},c)$
      \ENDIF
    \ENDFOR
  \ENDWHILE
  \RETURN $z^*$
  \end{algorithmic}
\end{algorithm}

The second modification concerns the exact fallback. When the selected pricer finds no improving column, an exact MWIS solver searches for the first improving column rather than for one with the minimum reduced cost. Each pricing or fallback call is limited to 60\,s. If the fallback times out without finding a column, we repeat the cycle of heuristic pricing and fallback without resolving the RMP. Each repetition counts as another CG iteration. If CG stops before convergence at a B\&P node, the RMP dual values give a valid node lower bound of $\sum_v \pi_v / \max\{1,U\}$, where $U$ is an upper bound on the MWIS pricing objective. We obtain $U$ from the linear relaxation of the edge formulation, or use $\sum_v \pi_v$ if this relaxation is not solved to optimality. We further optimized the unified CG and B\&P implementation relative to \citet{AntonovEtAl2026}, including its C++ routines for sampling independent sets and computing reduced costs. We also reduced repeated work in the RMP and exact fallback solvers.

\FloatBarrier
\clearpage

\bibliographystyle{elsarticle-harv}
\bibliography{references}

\end{document}